# AIDA automates multi-part CAD assembly design from open-ended functional intent

Lingjia Zhang[1], Tianze Huang[1], Haoyang Zhao[1], Changyu Liu[1], Youyi Bi[1]*

[1]Global College, Shanghai Jiao Tong University, Shanghai, China

*Corresponding author.

Contributing authors: hazelzhang@sjtu.edu.cn; jiulou11@sjtu.edu.cn; zhaohaoyang@sjtu.edu.cn; skystrikelcy@sjtu.edu.cn;

*youyi.bi@sjtu.edu.cn

## Abstract

*Automating early-embodiment design of multi-part Computer-Aided Design (CAD) assemblies from functional intent remains challenging because existing generative design approaches struggle to resolve geometric interdependencies among components without predefined design specifications. We propose AIDA (Autonomous Intent-driven Design of Assemblies), a generative multi-part CAD assembly design framework that can maintain geometric consistency through the intent-anchored staged design commitment representation. It can also progressively establish interdependent design decisions and adaptively revise them with the centralized supervisor-specialist multi-agent architecture. We quantitatively assess conceptual planning, assembly realization, CAD delivery and geometric quality, as well as human-rated design quality. Experiments show that the proposed staged design representation facilitates conceptual design problem resolution and precise geometric realization. Across 27 open-ended design tasks, AIDA achieves 100% complete CAD delivery with zero measured solid overlap. AIDA also shows higher human-rated requirement satisfaction and novelty with less direct supervisory involvement than baseline workflows. Taken together, AIDA advances autonomous geometric assembly design by connecting open-ended reasoning with verifiable geometry.*

# Introduction

Early-stage engineering design often begins with functional intent expressed through a set of requirements and constraints[1], and designers need to make key decisions at this stage[2,3]. Automatically generating Computer-Aided Design (CAD) assemblies from functional intent would enable designers to explore and evaluate design solutions early in product development more efficiently. Generating an assembly from a functional brief involves several interdependent tasks, including defining its overall structure, determining the spatial arrangement and interfaces of components, and generating their shapes. These tasks span two closely related areas: conceptual design, which determines how parts are organized and connected to meet the brief, and CAD generation, which realizes those decisions of assembly geometry.

In conceptual design, early computational approaches used encoded design knowledge and computational reasoning to synthesize design concepts from functional requirements[4–6]. With the advent of large language models (LLMs), a wider range of tasks in conceptual design can now be supported, from interpreting user needs and formulating product design specifications to generating design concepts[7–10]. Systems such as iDesignGPT further integrate requirement analysis, concept generation and evaluation into a single design workflow[11]. Collectively, these studies have established a range of approaches for translating functional intent into conceptual design solutions.

In parallel, substantial progress has been made in CAD generation. Early generative methods produce CAD models through sequences of modeling operations or directly generate boundary representations[12,13]. Subsequent methods enable CAD generation from natural-language descriptions[14]. Research has also extended from individual parts to assemblies. AutoMate and JoinABLe predict mating relationships between existing CAD parts[15, 16], while CADKnitter generates complementary parts using textual descriptions and existing geometry[17]. Other approaches focus on generating CAD assemblies themselves. ArtiCAD plans components and joints before generating individual parts and uses feedback to revise earlier decisions[18]. SPADA uses executable tests to check assembly constraints and guide the refinement of CAD code[19]. AssemCAD explicitly defines mating relationships, computes component placements through deterministic geometric operations and verifies interfaces against the resulting geometry[20]. In summary, these studies have advanced the generation of CAD parts and assemblies from diverse inputs, including textual descriptions, images and existing CAD geometry.

However, generating CAD assemblies from functional intent is not a matter of simply combining conceptual design with CAD generation. For example, designing a drawer that slides within a cabinet requires coordinating the cabinet opening, drawer dimensions, and rail interfaces, such that changes to one may necessitate corresponding revisions to the others. Several studies[21] have sought to bridge conceptual design and CAD generation[22]. Müller et al.[23] linked functional models with CAD models to automatically generate alternative design concepts, although the automated exploration was confined to combinations of predefined design solutions. Req2CAD[24] extended this capability by supporting functional decomposition, function–structure reasoning and parametric CAD generation, but the integration and assembly of individual components remained the responsibility of the designer. Shi et al.[25] demonstrated autonomous mechanical design through a knowledge-grounded multi-agent framework integrating engineering analysis, component modeling and assembly generation. However, its reliance on existing assembly patterns leaves its applicability to designs without suitable precedents an open question.

Taken together, two major challenges arise in the process of generating CAD assemblies from functional intent. First, it is difficult to progressively establish interdependent design decisions when functional requirements alone do not determine the assembly structure. Functional requirements specify what a product should achieve but leave open the choice of components, their functional roles and their structural relationships[26]. Even after a structural solution has been established, further decisions are required to translate these relationships into concrete geometry. These decisions cannot be made independently. The intended assembly relationships constrain the geometry of individual components, while mating features across components must be compatible in position, dimension and orientation[27,28]. Consequently, neither a plausible conceptual design nor individually valid CAD parts guarantee a geometrically coherent assembly that satisfies the original functional requirements.

Second, even when interdependent design decisions can be progressively established, revising these decisions throughout the design process remains difficult. Yet such revisions are often unavoidable in engineering design[29]. Early design decisions must be made before their geometric feasibility can be fully assessed. As the design becomes more concrete, previously plausible decisions may prove incompatible with assembly constraints, making further progress impossible without revisiting them. The difficulty of revision lies in the interdependencies among design decisions across levels of abstraction[30,31]. A geometric conflict detected during CAD generation may originate from an inconsistent interface specification or an unsuitable conceptual design decision rather than an error in CAD modeling itself. Moreover, revising one decision may necessitate changes to others and invalidate previously satisfied requirements[32]. Effective design iteration therefore requires global coordination of design decisions rather than isolated corrections of individual problems.

Here we introduce AIDA (Autonomous Intent-driven Design of Assemblies), an agentic framework for generating early-embodiment CAD assemblies from functional intent. AIDA addresses the two challenges through an Intent-Anchored Staged Design Commitment Representation and a Centralized Supervisor–Specialist Multi-Agent Architecture (see Fig. 1).

The core idea of the intent-anchored staged design commitment representation is to progressively establish interdependent design decisions across levels of abstraction. Partial solutions set at higher levels of abstraction define and constrain the design problems to be resolved at lower levels[33]. By explicitly representing these partial solutions as design commitments, we develop interdependent decisions in assembly generation across three linked levels of abstraction, progressively clarifying the design problem, determining how multiple parts collectively realize the intended functions, and translating their assembly relationships into shared, computable geometric specifications. Crucially, spatial and interface constraints are determined at the assembly level before individual part geometries are generated, enabling deterministic geometric computation and coordinated part-level construction. Throughout this progression, the original functional intent is retained as an independent reference against which design commitments at each level can be assessed.

In addition, a centralized Supervisor–Specialist multi-agent architecture enables cross-level coordination, with the Supervisor overseeing consistency across design stages and coordinating the corresponding specialist agents. While specialist agents and deterministic computational tools develop and realize design decisions, the Global Supervisor evaluates the evolving design against the original functional requirements, accumulated design commitments and feedback from intermediate reviews and geometric verification. When problems arise, the Supervisor determines which design decisions need to be revisited and at which level of abstraction to intervene, rather than restricting corrections to the stage at which the problem manifests. Revisions to earlier design decisions invalidate affected downstream results, allowing relevant design tasks to be selectively resumed while preserving unaffected design outcomes. This architecture enables adaptive design progression through global assessment, targeted revision and coordinated execution.

We evaluated AIDA using a set of criteria and metrics spanning conceptual planning, assembly realization, CAD delivery, geometric quality and human-rated design quality. Experiments across 24 design cases showed that the proposed staged planning increased the proportion of fully resolved design problems from 8.9% to 44.3%, while ablation experiments on 12 assemblies highlighted the importance of collective assembly intent and deterministic feature construction for precise geometric realization. Across 27 open-ended design tasks, AIDA generated valid CAD geometry for all tasks, with confirmed complete delivery and zero measured solid overlap in multi-part assemblies with complete pairwise measurements. Furthermore, in comparisons using the same supervisory model, AIDA achieved higher human ratings for requirement satisfaction and design novelty with less direct supervisory involvement in core design and CAD modeling. Together, these findings demonstrate that integrating staged design commitments with adaptive global supervision enables autonomous CAD assembly design that is both functionally grounded and geometrically valid.

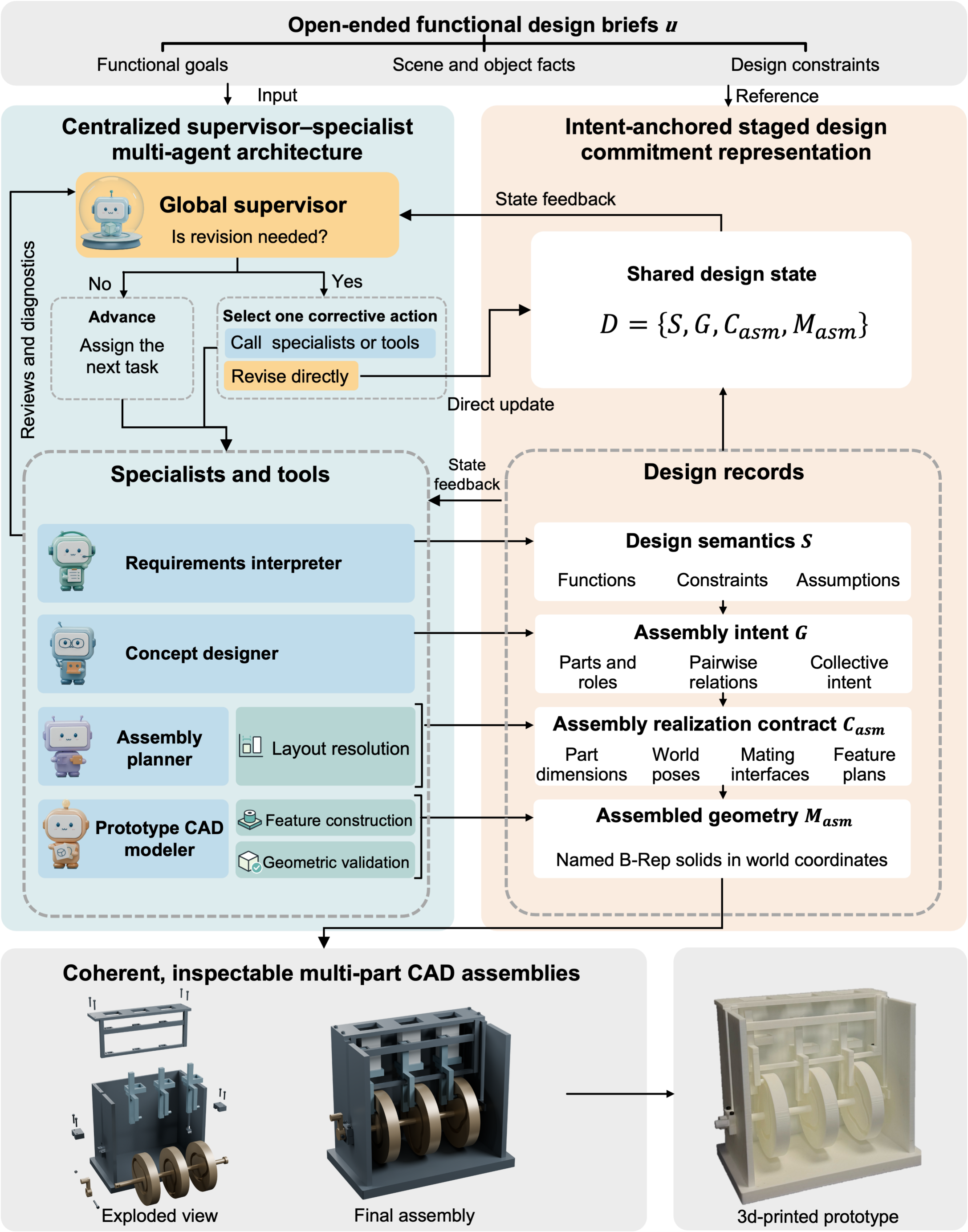

**Fig. 1 | Overview of AIDA for generating multi-part CAD assemblies from open-ended functional design briefs.** AIDA integrates a centralized supervisor–specialist multi-agent architecture with an intent-anchored staged representation of design commitments. Given a functional design brief $u$, the global supervisor coordinates

specialist agents and geometric tools, using state feedback and diagnostic information to determine whether to advance the design or initiate a targeted revision. The supervisor can delegate corrective tasks or directly update the shared design state $D$. This state comprises design semantics $S$, assembly intent $G$, the assembly realization contract $C_{\mathrm{asm}}$, and the assembled geometry $M_{\mathrm{asm}}$. Vertical arrows between design records indicate information dependencies across stages. The bottom row illustrates an example output through an exploded view, the final CAD assembly, and its 3D-printed prototype.

# Results

## Overview of AIDA

Starting from an open-ended functional design brief, AIDA generates multi-part CAD assemblies through successive updates to a shared design state (Fig. 1). The staged representation structures the evolving design decisions, while the supervisor–specialist architecture coordinates their development, realization and revision. The intermediate representations serve both as records of design commitments and as shared information through which specialist agents and computational tools coordinate their activities.

The Global Supervisor selects design and computational tasks based on the original functional requirements and the current design state. Specialist agents and deterministic computational tools operate on relevant design commitments, with their outputs and review feedback updating the shared state and informing subsequent supervisory decisions. Depending on the evolving design state, the Supervisor can advance the design towards more concrete specifications or revisit existing commitments across levels of abstraction. Changes to earlier commitments invalidate affected downstream results, allowing relevant tasks to be selectively resumed while preserving unaffected design outcomes. In this way,

AIDA preserves the logical dependencies among design decisions without imposing a fixed sequence of task execution.

## Case study: from functional intent to a multi-part CAD assembly

We use a pet feeding stand to illustrate how AIDA progressively translates functional intent into a multi-part CAD assembly (see Fig. 2). The original design brief called for a self-supporting indoor stand for an adult cat and a medium-sized dog. The dog should feed at a low position, the cat should use an elevated bowl, and the arrangement should prevent the dog from contacting the cat food while allowing the owner to remove, refill and clean the bowls.

Starting from this brief, requirement clarification and knowledge-assisted reasoning established the functional and engineering boundaries captured in the design semantics (Fig. 2a). Knowledge-grounded reference conditions included a 500-800 mm range for stable surfaces accessible to the cat and a maximum contact height of 650 mm for the dog. Requirement clarification further established a maximum product envelope of 900 × 650 × 1200 mm and a 50 mm rear wall clearance.

During concept development, AIDA translated the functional intent and expected behaviors into structural decisions and assembly relationships (Fig. 2b). Feeding-zone separation was expressed through a front-low, rear-high arrangement of the dog bowl tray and cat bowl tray, respectively. The self-supporting requirement informed a stable base and load-bearing frame, while bowl maintenance informed the provision of service-access space. The independent jump platform was incorporated as a separate structural element. Together, these decisions defined the part roles, assembly relations and overall structural organization of the selected concept.

The assembly realization contract further developed these structural decisions into dimensional, spatial and interface specifications (Fig. 2c). The resolved layout positioned the dog-bowl seat at approximately 80 mm above the ground, the independent jump platform at 591 mm and the cat-bowl seat at 782 mm. The base, posts and braces formed the intended self-supporting arrangement. The resulting assembly envelope measured $872.5 \times 637.5 \times 822$ mm, remaining within the specified maximum dimensions. These spatial specifications translated the conceptual design decisions into geometrically defined and measurable assembly conditions.

Guided by the assembly specifications, PartAgents generated B-Rep geometry for individual part prototypes, while instance-specific geometric operations were applied to realize the required interfaces and connection features (Fig. 2d). The generated components included the base, posts, braces, bowl supports, guard and jump-platform elements. The assembly also incorporated fasteners and other connection hardware. Their geometry and spatial placement were coordinated through the assembly specifications, producing a multi-part B-Rep assembly with distinct part identities and spatial relationships.

The final CAD assembly and its visualization using physically based rendering (PBR) are shown in Fig. 2e. This example illustrates how functional intentions were progressively elaborated into structural decisions, spatial specifications and inspectable CAD geometry.

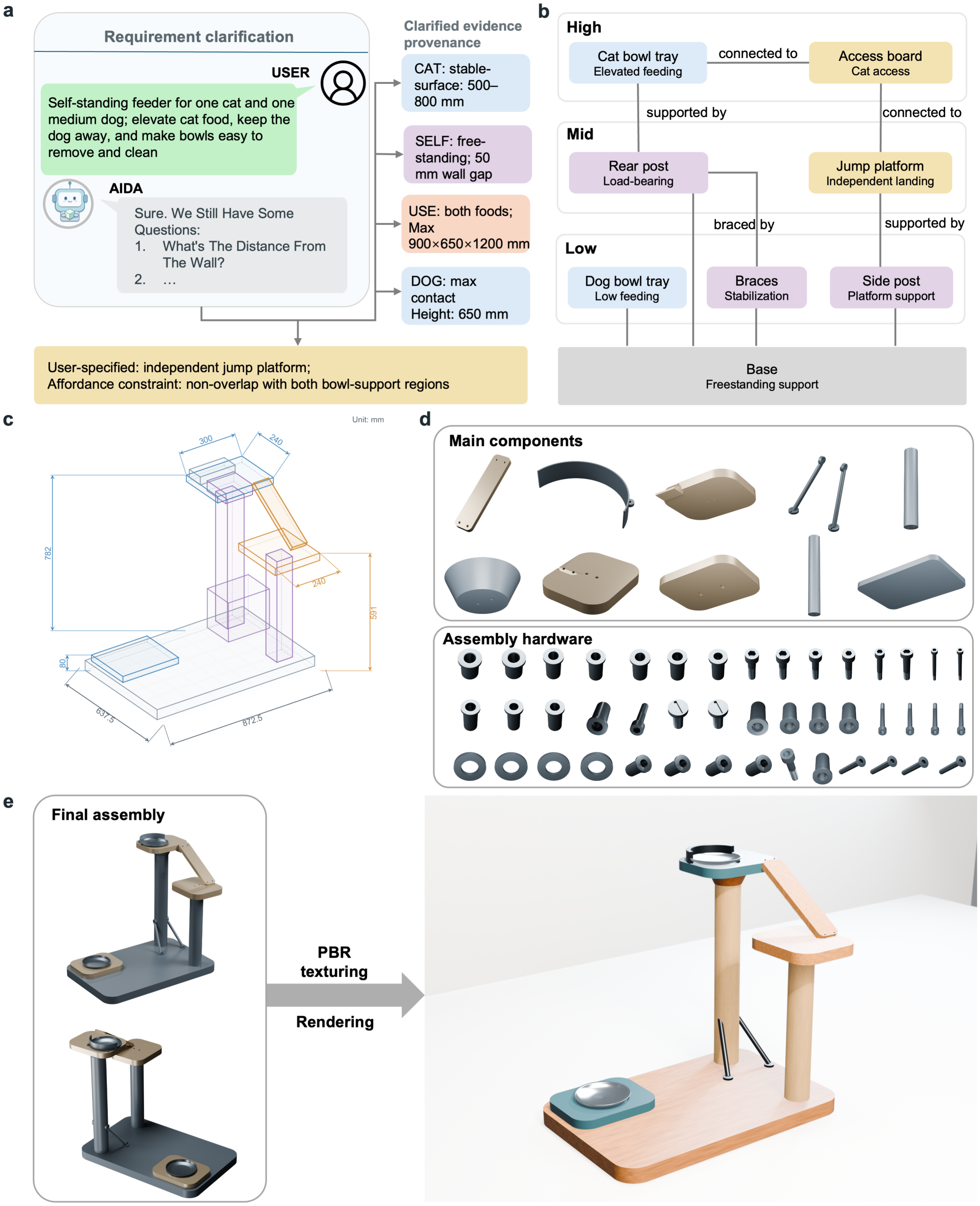

**Fig. 2 | From functional intent to a multi-part CAD assembly.** **a** Requirement clarification and knowledge-grounded reference conditions for a pet feeding stand (design semantics). **b** Part roles, assembly relationships and overall structural organization (assembly intent). **c** Dimensional and spatial specifications of the assembly (assembly

realization contract). **d** Geometry of individual components, including structural parts and connection hardware. **e** Final CAD assembly from two viewpoints (left) and its visualization using physically based rendering (PBR; right).

## Staged design commitments facilitate conceptual problem resolution

We next examine whether the Intent-Anchored Staged Design Commitment Representation helps translate functional intent into explicit structural decisions at the concept stage. To this end, we constructed a set of 24 assembly design cases, spanning diverse engineering challenges, including selective access, directional object handling, structural support, guided movement, multi-object accommodation and adaptation to changing spatial or functional requirements. For each case, we compared AIDA’s staged conceptual planning (Staged) with direct conceptual planning (Direct). Both routes received the same original design briefs and clarification answers and used GPT-5.4 with low reasoning effort. Staged progressively developed design semantics and assembly intent through concept exploration and functional–structural reasoning, whereas Direct planning generated an assembly concept directly from the intent without these explicit intermediate representations and reasoning stages.

To assess the extent to which functional intent was translated into structural decisions, we derived three to five assessment criteria for each case from its original functional briefs and clarifications (see Fig. 3a). In total, this resulted in 79 criteria. Each criterion reformulated a case's functional requirement into a question about the structural decision needed to satisfy it. We rated each criterion at three levels: resolved, where the physical principle, structural elements and necessary relationships are specified; partially resolved, where a relevant structural strategy is articulated, with its principal structural elements and relationships outlined; and unresolved, where no adequate structural strategy is identified. Outputs were evaluated by an LLM[34] using the same criteria for both routes in each case.

Staged achieved substantially better resolution of core design problems than Direct (Fig. 3b). While Direct left nearly half of the assessed problems unresolved (46.8%), Staged addressed every problem at least partially. The proportion of fully resolved problems also increased from 8.9% to 44.3%.

This improvement was further reflected in the paired assessments of individual design problems (Fig. 3c). For 55 of the 79 assessment criteria, Staged received a higher resolution rating than Direct, with no criterion receiving a lower rating. These results suggest that staged representations and the associated reasoning process facilitate the translation of functional intent into structural decisions before geometric realization.

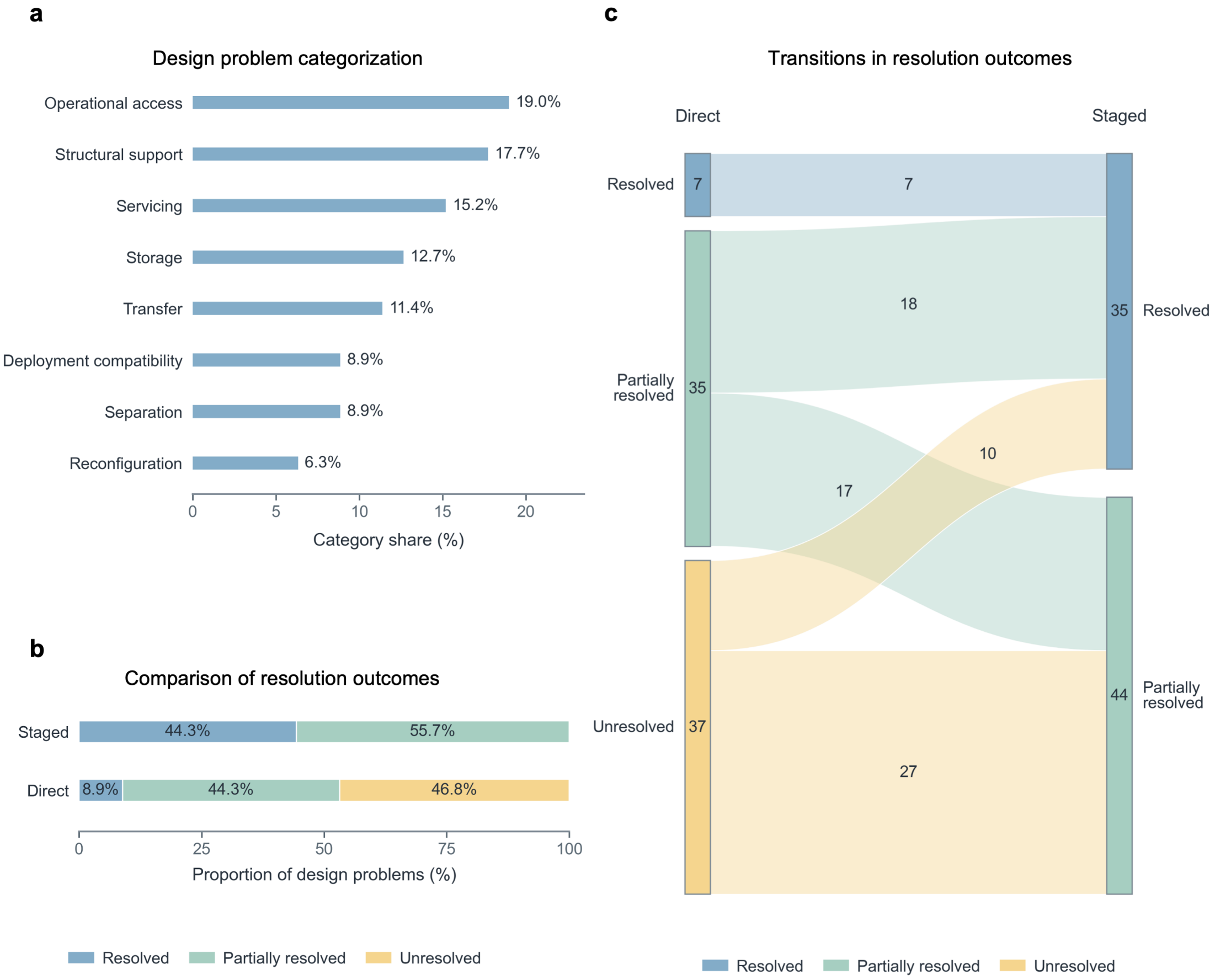

**Fig. 3 | Structural resolution of functional intent through staged representations. a** Distribution of 79 assessment criteria across eight categories of engineering design problems in 24 assembly design cases. **b** Proportions of design problems rated as Resolved, Partially resolved and Unresolved under Staged and Direct. **c** Paired comparison of resolution levels for individual design problems between Direct and Staged. Flow widths represent the numbers of design problems associated with each transition.

## Staged design commitments support precise geometric realization

We next evaluate how the assembly representation enables the translation of upstream structural design commitments into geometrically valid CAD assemblies. Using a benchmark of 12 multi-part assembly cases with predefined assembly intents, we conducted component ablations to investigate how collective assembly organization, interface coordination, prototype–instance mapping and deterministic B-Rep feature construction contribute to multi-part assembly realization. We evaluated the generated B-Rep assemblies against predefined structural, interface and required B-Rep features. We additionally evaluated interface alignment accuracy, prototype–instance consistency and computational efficiency through model calls, token consumption and runtime.

Under the complete AIDA realization pipeline, all 12 benchmark assemblies satisfied the strict assembly-realization criterion. Representative assemblies demonstrate the realization of through-hole, dado groove and cross-lap features (see Fig. 4a). In the representative shelf assembly supported by two side panels, the bilateral support requirement was realized through spatial placement, mating interfaces and deterministic dado cuts, while repeated structural components shared a common prototype. Across the benchmark, AIDA satisfied all applicable evaluation criteria, including 16/16 structural predicates, 16/16 interface checks, 8/8 prototype–instance checks and 16/16 required B-Rep feature checks. All 12 assemblies were free of undeclared solid interference. Furthermore, across 12 through-hole and groove interfaces assessed using paired coordinate frames, the maximum measured positional and angular alignment errors were 0 mm and 0°, respectively, demonstrating precise geometric coordination across independently generated components.

Systematic ablations revealed distinct roles for the components supporting assembly realization (Fig. 4b, c). Removing collective assembly intent caused all four applicable dual-support cases to fail at the spatial layout stage, reducing strict realization from 4/4 to 0/4, even though some local structural relations remained detectable. These results show that pairwise assembly relations alone were insufficient to realize collective structural requirements such as bilateral support. Disabling deterministic feature construction reduced strict assembly realization from 12/12 to 0/12, as the generated geometries failed to satisfy the required through-hole, groove or cross-lap feature checks. Removing explicit interface specifications had a more localized effect: 15/16 interface checks remained valid, and 11/12 cases satisfied strict assembly realization. The single failure occurred at the feature-validation stage, where a Boolean cut removed 14.7% more material than specified. This indicates that explicit interface specifications primarily affect local geometric feature construction.

Prototype–instance mapping primarily contributed to computational efficiency (Fig. 4d). Removing prototype reuse left all eight applicable cases geometrically correct but substantially increased computational cost. Compared with generation without reuse, prototype reuse reduced mean model calls from 10.5 to 6.5 (38.1%), token consumption from 16,423.9 to 9,333.5 (43.2%), and measured time from 72.07 to 42.18 s (41.5%). Prototype reuse therefore reduced redundant geometry generation without changing geometric correctness in these cases.

Across the ablation suite, failures occurred at distinct stages of assembly realization, ranging from spatial layout failures following the removal of collective assembly intent to local feature violations caused by missing interface specifications and generation or validation failures without deterministic feature construction. These results reveal the complementary roles of collective assembly organization, explicit interface specifications and deterministic geometric operations in achieving coordinated multi-part B-Rep geometry. Prototype–instance mapping further improves computational efficiency by reducing redundant part generation.

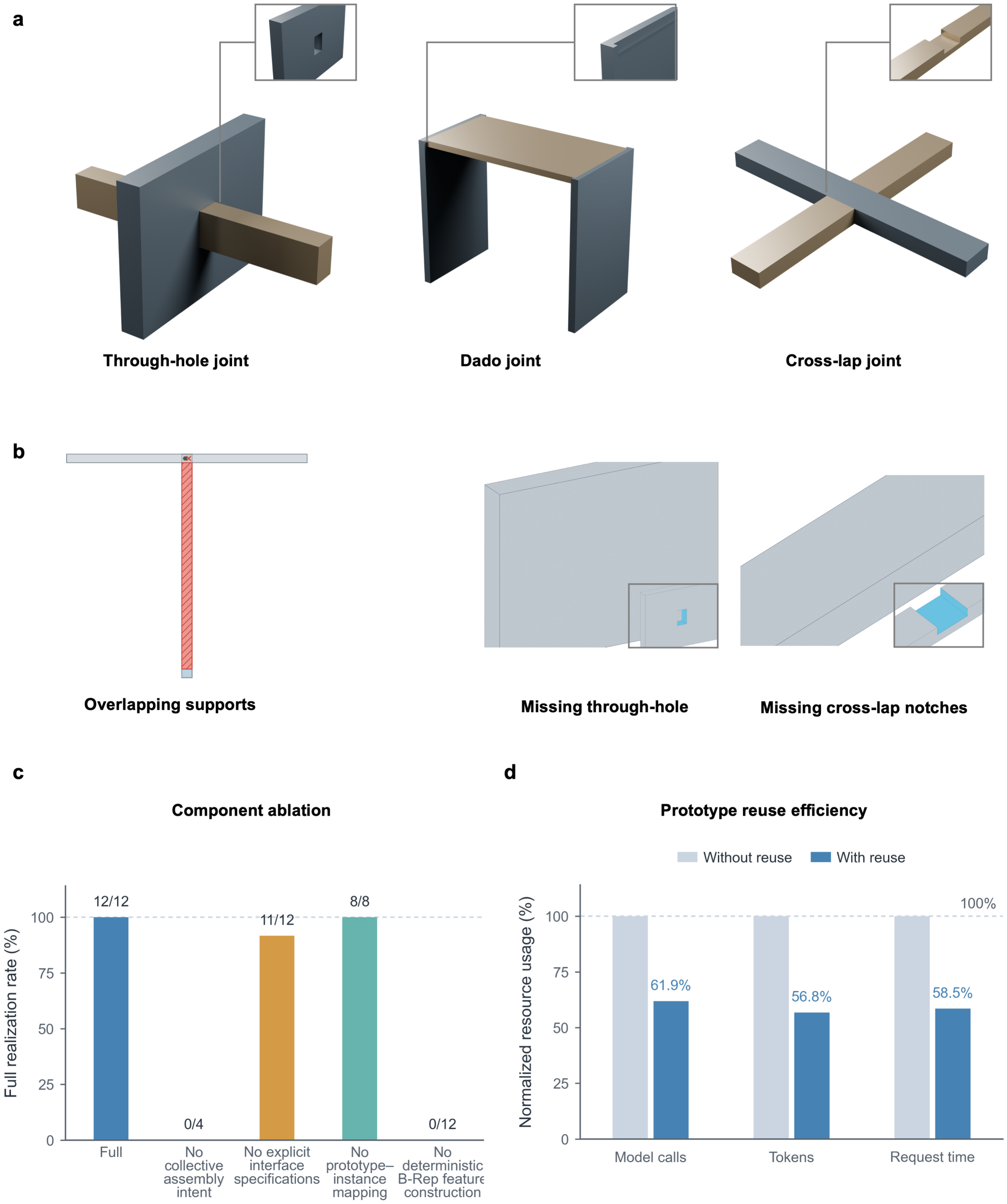

**Fig. 4 | Effects of component ablations on assembly realization and computational efficiency.** **a** Representative CAD assemblies generated by AIDA, illustrating through-hole, dado and cross-lap joints. Insets show enlarged views of the corresponding geometric features. **b** Representative failure modes under component ablations, including overlapping

supports, a missing through-hole and missing cross-lap notches. **c** Full realization rates for AIDA and its ablated variants across 12 assembly cases with predefined assembly intents. Fractions indicate the number of cases satisfying all applicable realization criteria relative to the number evaluated. Ablations of collective assembly intent and prototype–instance mapping were restricted to four cases requiring bilateral support and eight cases containing repeated components, respectively. **d** Computational resource usage with and without prototype reuse across the same eight cases. Model calls, token consumption and cumulative model-request time are normalized to their corresponding totals without prototype reuse.

## High CAD delivery coverage and geometric quality in open-ended design tasks

We next evaluate the end-to-end performance of AIDA against three independent CAD agents powered by Kimi K3.1 Pro, GPT-5.6 Luna (low reasoning effort) and GPT-6.1 Sol (high reasoning effort), respectively. All four systems received the same requirements and environmental information across 27 open-ended assembly design tasks. The independent agents autonomously planned designs, generated CAD models, executed code and revised their designs based on execution and geometric feedback. For descriptive analysis, the tasks were grouped into four categories: simple static structures (7 cases), simple motion mechanisms (3 cases), complex spatial assemblies (8 cases) and complex coordinated mechanisms (9 cases).

We evaluated the delivered CAD assemblies directly from their STEP files and B-Rep geometry using four metrics: B-Rep validity, confirmed complete CAD delivery, the number of overlapping part pairs exceeding predefined thresholds, and the maximum relative overlap within each case. The first two metrics were evaluated across all 27 tasks, whereas the latter two were evaluated only for valid multi-entity deliveries with complete pairwise measurements.

AIDA, Kimi and Luna delivered valid B-Rep geometry for all 27 tasks, whereas Sol delivered valid geometry for 22 tasks (Fig. 5a). The confirmed complete CAD delivery rates for complete CAD delivery were 100%, 88.9%, 100% and 81.5% for AIDA, Kimi, Luna and Sol, respectively (Fig. 5b). These results show that all four systems demonstrated the ability to generate valid CAD geometry, although their delivery coverage differed.

More pronounced differences were observed in the spatial relationships between generated parts (Fig. 5c, d). Neither AIDA nor Sol exhibited overlapping part pairs exceeding the predefined thresholds among their measurable multi-entity deliveries. In contrast, Kimi and Luna produced 87 and 107 such pairs across 8 and 18 cases, respectively. The mean case-wise maximum relative overlap was 0% for AIDA, compared with 14.90% for Kimi, 25.62% for Luna and 0.0219% for Sol. These results demonstrate AIDA's superior ability to control solid overlap in generated CAD assemblies.

AIDA maintained its advantage in solid overlap control even in complex coordinated mechanisms, for which AIDA, Kimi and Luna each delivered nine measurable multi-entity assemblies. The mean case-wise maximum relative overlap was 0%, 13.88% and 35.75%, respectively. Across the evaluated tasks, AIDA combined high CAD delivery coverage with zero measured solid overlap in all its measurable multi-entity assemblies.

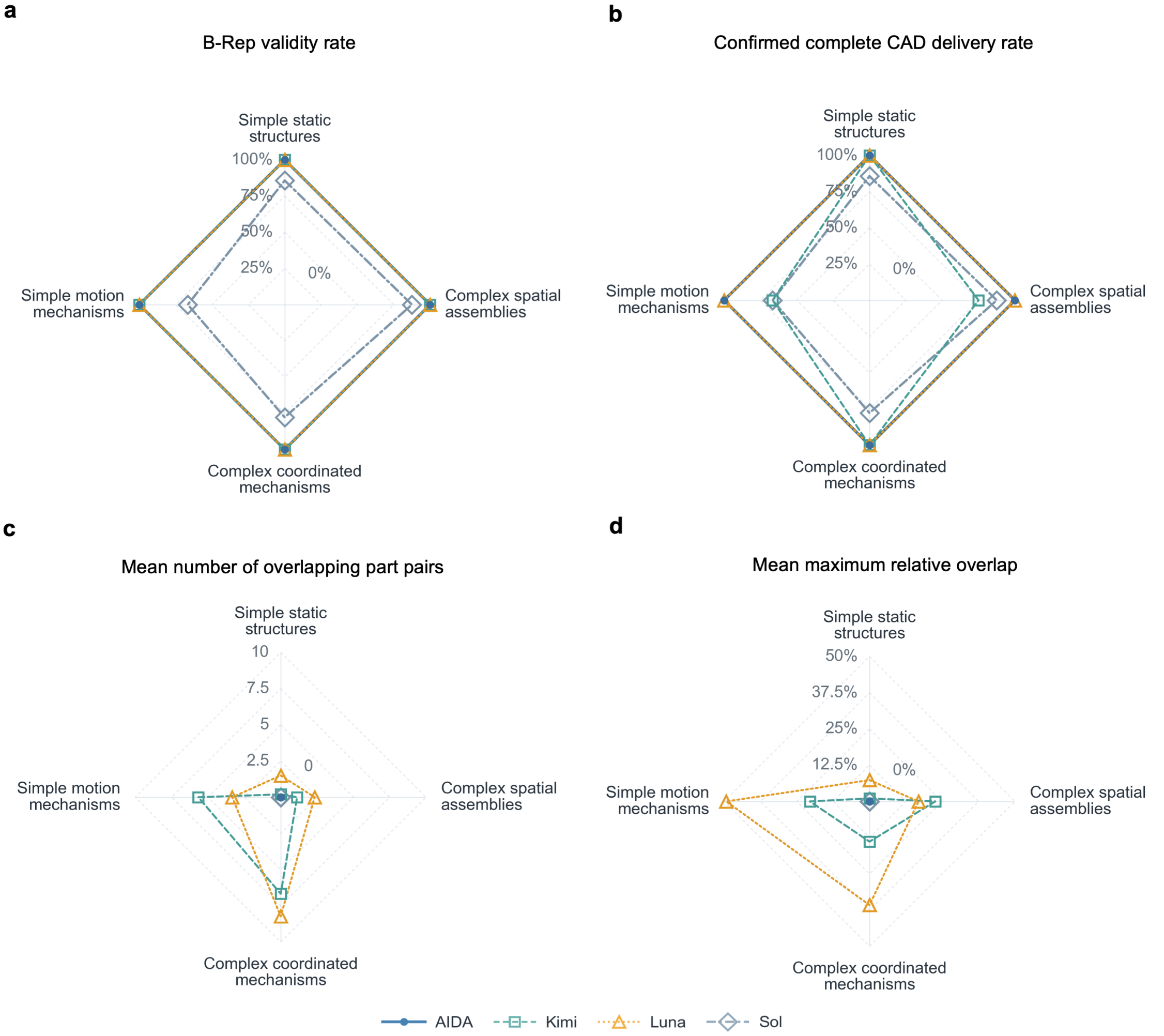

**Fig. 5 | End-to-end CAD delivery and geometric quality across task categories.** AIDA and three baseline CAD agents were evaluated on 27 open-ended assembly design tasks, comprising simple static structures ($n = 7$), simple motion mechanisms ($n = 3$), complex spatial assemblies ($n = 8$) and complex coordinated mechanisms ($n = 9$). **a** B-Rep validity rate. **b** Confirmed complete CAD delivery rate, representing a lower bound on complete delivery. **c** Mean number of overlapping part pairs per case exceeding the predefined thresholds. **d** Mean case-wise maximum relative overlap. Metrics in **a** and **b** were evaluated across all tasks within each category, whereas those in **c** and **d** were evaluated only for valid multi-entity deliveries with complete pairwise overlap measurements.

## Higher human-rated design quality with less direct supervisory involvement

Beyond geometric realization, we investigated whether AIDA could improve the quality of design solutions while reducing reliance on the Supervisor for core design decisions and CAD implementation. Three workflows are the General CAD Agent (B1), the Plan-then-CAD Agent (B2) and AIDA. They are equipped with the same Supervisor model (GPT-6.1 Sol with high reasoning effort), but differed in how the design process was structured and executed. B1 proceeded directly from the functional brief to CAD generation, whereas B2 first developed an explicit product design specification before generating CAD geometry. All three workflows used the same supervisory model. Representative CAD assemblies generated by B1, B2 and AIDA illustrate differences in component configurations, structural arrangements and functional mechanisms across the three workflows (see Fig. 6a).

To systematically assess the quality of these design solutions, we conducted a comparative human evaluation with 51 students recruited at Shanghai Jiao Tong University, comprising 20 undergraduate, 17 master’s and 14 doctoral students. Of the 51 participants, they all reported the ability to independently perform basic CAD modeling or simple assembly tasks, or experience with more complex CAD work.

The evaluation followed a within-subject design covering 14 tasks selected from the benchmark. For each task, participants reviewed the original design requirements and inspected three corresponding design proposals through interactive three-dimensional viewers, supplemented by brief descriptions and visualizations of different states of use. The identities of the generating workflows were concealed, and the presentation positions of the proposals were balanced across participants. All 51 participants passed the comprehension checks and completed the evaluation of all 42 design proposals. We focused on two dimensions of perceived design quality: requirement satisfaction and design novelty, both assessed on five-point scales. Statistical comparisons were based on participant-level mean ratings using two-sided Wilcoxon signed-rank tests[35] with Holm correction[36].

AIDA received higher ratings than both baselines in perceived requirement satisfaction and design novelty (Fig. 6b). The largest differences were observed in design novelty, for which AIDA achieved a mean score of 3.12 compared with 2.88 for both B1 and B2 (both adjusted $P < 0.001$). For perceived requirement satisfaction, AIDA achieved a mean score of 4.16, exceeding those of B1 (4.04, adjusted $P = 0.0455$) and B2 (4.01, adjusted $P = 0.0013$). These results demonstrate that AIDA’s advantages extend beyond geometric realization to the perceived quality of the underlying design solutions.

Given that all three workflows shared the same Supervisor model, we further examined how core design responsibilities were distributed within each workflow. We analyzed 81 historical run records across all 27 design tasks, focusing on two forms of direct Supervisor involvement: determining or modifying core structural solutions and directly authoring or replacing the CAD modeling logic of core functional components or major mechanisms.

The proportion of cases in which core structural solutions were developed without documented direct Supervisor involvement was 81.5% for AIDA, compared with 40.7% for B1 and 51.9% for B2 (Fig. 6c). Similarly, the proportion of cases without documented direct Supervisor implementation of core CAD geometry was 88.9% for AIDA, compared with 48.1% for B1 and 66.7% for B2. Although direct geometric modifications by the Supervisor remained common across all three workflows, AIDA substantially reduced the extent to which the Supervisor directly undertook core design and CAD modeling tasks.

To further characterize the role of the Supervisor in adaptive design revision, we retrospectively examined 38 documented corrective revision events across the 27 AIDA tasks. These events were associated with 57 distinct design issues, of which 42 (73.7%) involved revisions across multiple levels of design abstraction, spanning functional behavior, structural organization and geometric implementation. Subsequent reviews and measurements provided evidence of resolution for 38 issues (66.7%) and partial resolution for another 14 (24.6%). These observations indicate that the Supervisor remained actively involved in coordinating revisions across design levels despite its relatively limited direct involvement in core structural design and CAD implementation.

Together, these findings show that AIDA achieved higher perceived requirement satisfaction and design novelty while enabling the Supervisor to coordinate revisions across design levels with less direct involvement in core structural design and CAD implementation.

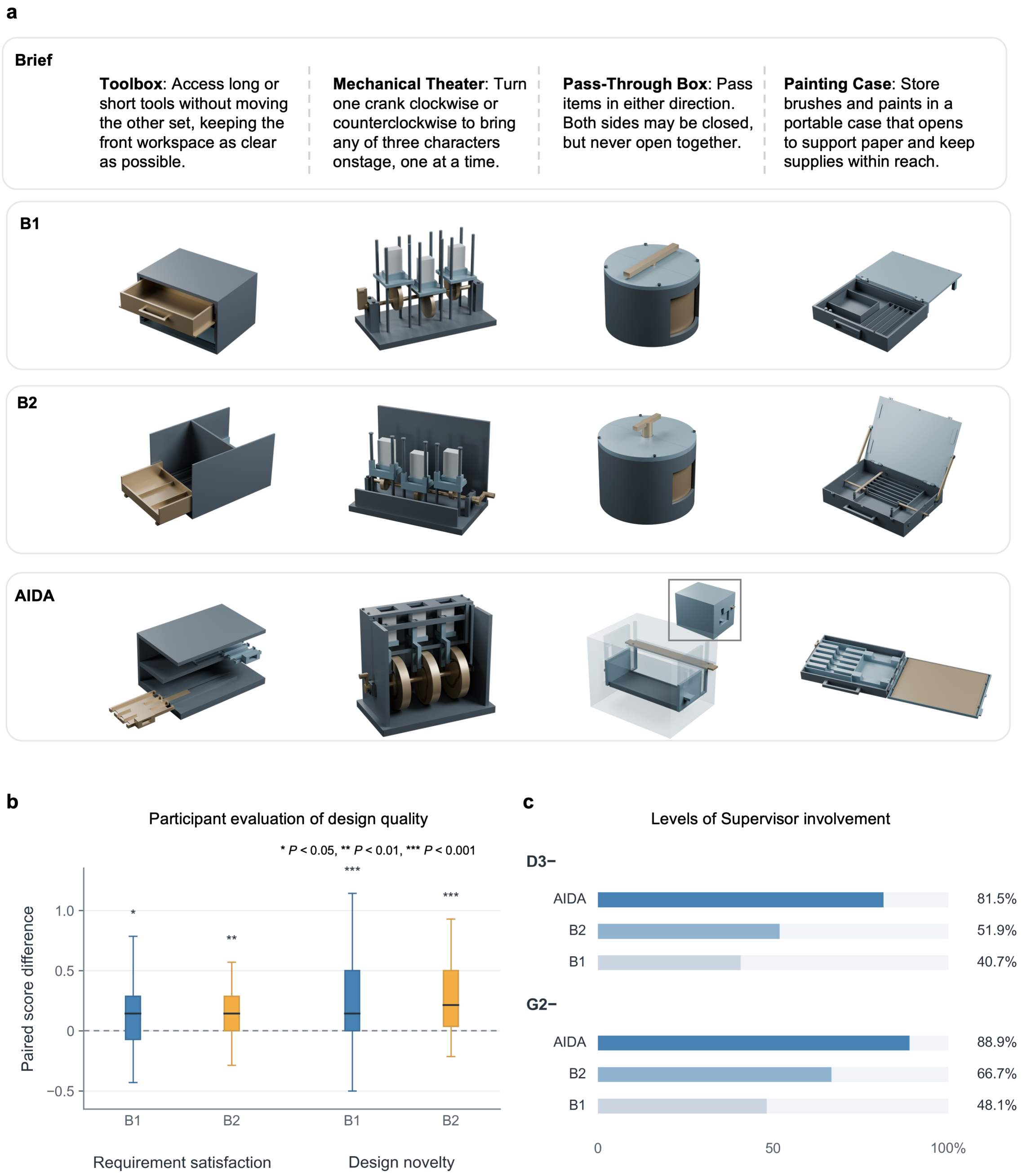

**Fig. 6 | Human evaluation of design quality and levels of Supervisor involvement. a** Qualitative comparison of CAD assemblies generated by B1, B2 and AIDA for four representative design tasks, with the corresponding design briefs shown above. **b** Participant-level paired score differences (AIDA minus baseline), averaged across the

same 14 design tasks (n = 51 participants). Center lines indicate medians, boxes span the interquartile range (IQR), and whiskers extend to the most extreme observations within $1.5 \times$ IQR of the quartiles. Statistical significance was assessed using two-sided Wilcoxon signed-rank tests with Holm correction (Holm-adjusted P values: requirement satisfaction, $P = 0.0455$ for AIDA vs B1 and $P = 0.00130$ for AIDA vs B2; design novelty, $P = 2.11 \times 10^{-4}$ for AIDA vs B1 and $P = 5.88 \times 10^{-6}$ for AIDA vs B2). **c** Proportions of cases without documented direct Supervisor involvement in determining core structural solutions (D3−) or implementing core CAD geometry (G2−), based on 27 design tasks per workflow. All three workflows employed the same Supervisor model (GPT-6.1 Sol with high reasoning effort).

## Discussion

Our findings suggest that autonomous geometric assembly design depends not only on the ability to generate plausible design solutions but also on the ability to maintain consistency between functional intent, structural decisions and geometric realization throughout an evolving design process. AIDA addresses this problem by separating the logical dependencies among design commitments from the execution order of design tasks. Through the integration of staged design representation and global supervision, assembly generation becomes a closed-loop process of explicit commitment, deterministic realization and evidence-driven revision.

Our experiments reveal that the gap between functional intent and valid assembly geometry is stratified rather than monolithic, involving different reasoning and computational challenges at different levels of abstraction. At the conceptual level, staged design representation facilitates the translation of functional intent into explicit structural decisions, reducing unresolved design problems and increasing the proportion of fully resolved problems. At the geometric level, however, conceptual clarity alone is insufficient.

The assembly-realization experiments show that pairwise relationships alone may be insufficient to capture collective structural conditions, while direct CAD code generation struggles to realize coordinated geometric features. By translating assembly-level design commitments into shared spatial and interface specifications, AIDA enables interdependent geometric decisions to be addressed through deterministic computation before and during individual part construction. These findings highlight the complementary roles of open-ended design reasoning and deterministic geometric computation in resolving interdependencies across levels of abstraction.

Our findings also shed light on the role of structured agentic architectures as foundation models continue to advance. The standalone CAD agents exhibited different trade-offs between delivery completeness and geometric quality, whereas AIDA achieved high delivery coverage with zero measured solid overlap in measurable assemblies. Moreover, under the same supervisory model, AIDA achieved higher human ratings for requirement satisfaction and design novelty while reducing direct supervisory involvement in core structural decisions and CAD implementation. This reduction does not imply the absence of supervisory participation; rather, it reflects a different distribution of design responsibilities between global supervision and specialized execution. These findings suggest that the capabilities of foundation models can be used differently depending on how design information, computational tasks and design responsibilities are organized. Structured agentic architectures may therefore complement advances in foundation-model capabilities rather than become redundant as these models improve.

Future research could extend AIDA in two complementary directions. First, expanding the current repertoire of deterministic geometric operators to accommodate a wider range of spatial constraints and interface features could enable the generation of more specialized mechanical assemblies. As automated verification currently focuses on geometric validity and assembly consistency, further integration of kinematic analysis, physics-based simulation and manufacturing constraints could extend verification to functional motion, structural performance and manufacturability, advancing autonomous assembly design towards functionally verified engineering designs.

Second, accumulated design trajectories, including both successful design commitments and subsequent revisions, could provide training data for specialist agents and supervisory policies, potentially improving computational efficiency and reducing the need for direct supervisory intervention. Given the limited scale of the current controlled assembly benchmark and human evaluation, future studies should also assess AIDA across a broader range of engineering applications and involve practicing engineers in evaluating the resulting designs.

More broadly, this work highlights the importance of connecting design reasoning, coordinated execution and verifiable engineering outcomes in advancing autonomous engineering design alongside the continued development of foundation models.

# Methods

## Problem formulation and method overview

Given an underspecified natural-language functional requirement $u$, AIDA constructs a multi-part assembly conceptual design with explicit part composition, assembly relationships and inspectable CAD geometry in B-Rep form. This task requires both structural design decisions and geometric realization specifications. We represent a candidate design $D$ with its design representations as:

$$D = (S, G, C_{asm}, M_{asm}) \tag{1}$$

where $S$ denotes design semantics, $G$ denotes assembly intent, $C_{asm}$ denotes the assembly realization contract and $M_{asm}$ denotes the assembled geometry. These representations capture the progressively adopted design decisions through which functional requirements are developed into an inspectable assembly candidate.

AIDA combines two methodological components: the Intent-Anchored Staged Design Commitment Representation, which organizes progressive design decisions across $S, G, C_{asm}$ to maintain alignment with the original brief $u$; and the Centralized Supervisor–Specialist Multi-Agent Architecture, which coordinates specialist model reasoning, deterministic geometric computation and iterative state revision to realize and verify $M_{asm}$ (see Fig. 7).

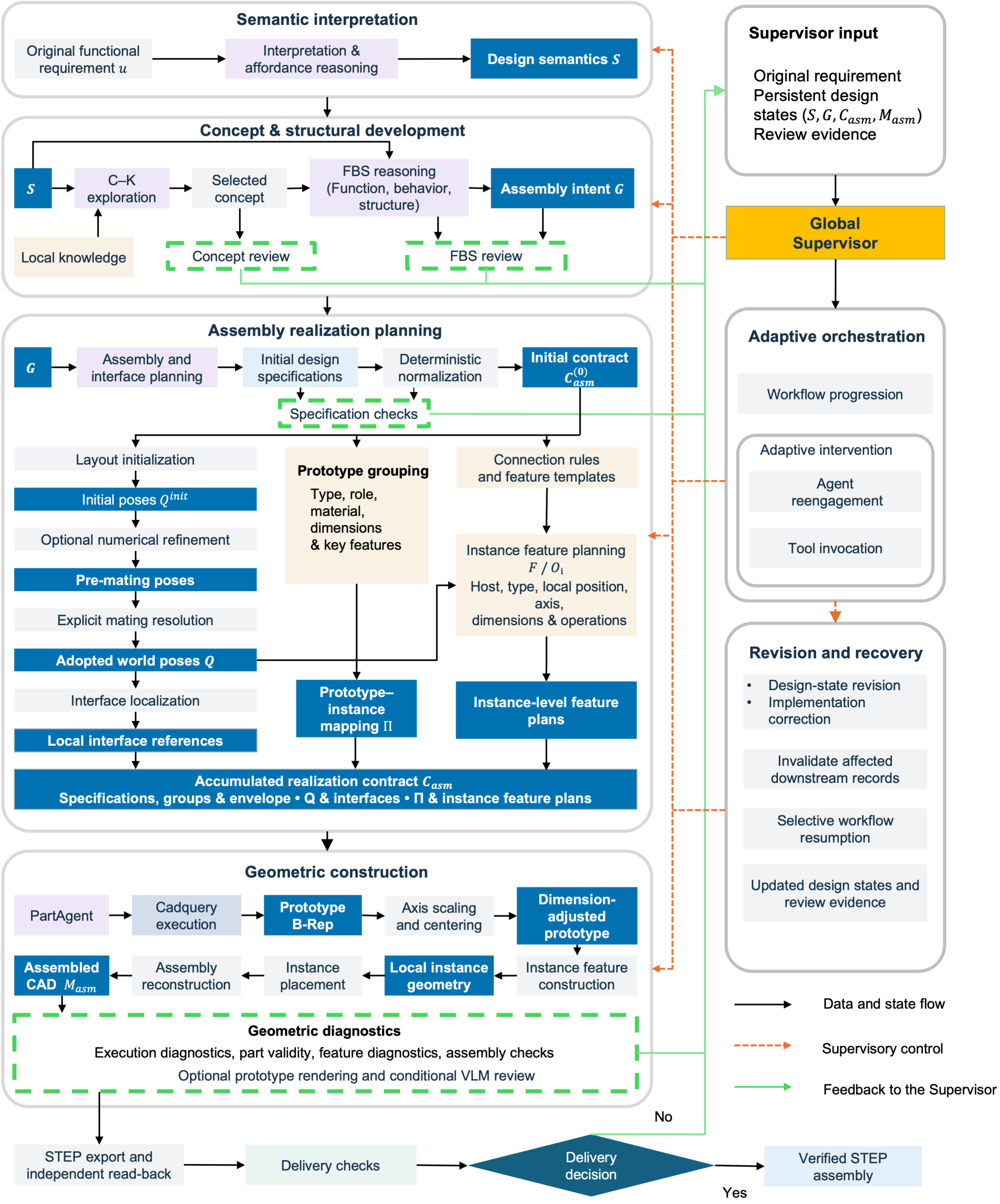

**Fig. 7 | Detailed workflow for autonomous CAD assembly design.** The workflow integrates semantic interpretation, concept and structural development, assembly realization planning, and geometric construction under the coordination of a global supervisor. Intermediate reviews and geometric diagnostics provide evidence for adaptive

orchestration, targeted revision and selective workflow resumption. Final delivery is subject to STEP export, independent read-back and delivery checks.

## Intent-Anchored Staged Design Commitment Representation

To maintain alignment between the original design intent and subsequent structural and geometric decisions when functional requirements are underspecified and design decisions are interdependent, AIDA introduces an Intent-Anchored Staged Design Commitment Representation. As design decisions progressively constrain subsequent choices, we explicitly represent adopted interpretations, assumptions, structural decisions, and geometric specifications as design commitments. These commitments, together with their supporting information and derived specifications, are organized into three representation levels: design semantics $S$, assembly intent $G$, and the assembly realization contract $C_{asm}$ (see Table 1).

**Table 1 | Information content of the intent-anchored staged design commitment representation.** The three representation levels organize design commitments and their supporting information from interpreted functional intentions to assembly relationships and geometric specifications.

| Representation | Core information |
| --- | --- |
| design semantics $S$ | Interpreted functional intentions, intended interactions, usage conditions, design constraints, adopted assumptions, and unresolved questions |
| assembly intent $G$ | Part identities and functional/structural roles, pairwise assembly relations, assembly-level organization, and cross-part design conditions. |
| assembly realization contract $C_{asm}$ | Normalized part specifications and nominal dimensions, assembly groupings and envelope specifications, world poses, interface and mating specifications, layout-derived interface references, prototype–instance mappings, and instance-level feature plans. |

The representations are maintained across persistent design commitments and generated specifications. The original requirement $u$ is retained as an independent reference against which subsequent structural and geometric decisions can be reviewed and refined.

Starting from the original requirement $u$, AIDA systematically clarifies the design problem by examining it from multiple complementary perspectives, including intended functions, users and interacting objects, anticipated behaviors, operating contexts, and engineering constraints. Through affordance-grounded reasoning[37], the system further examines the interactions and conditions under which the intended functions should be enabled or undesired outcomes prevented. This process identifies implicit functional needs, clarifies ambiguities, and distinguishes user-provided information from inferred intentions and design assumptions. Unresolved questions are retained in the resulting design semantics $S$, providing a structured basis for subsequent concept development.

Concept-knowledge (C-K) reasoning[38] explores candidate implementations with knowledge support from a configured local knowledge base and consolidates a selected concept with its design assumptions. Function-behavior-structure (FBS) reasoning[39,40] then elaborates functional goal into expected behaviors, then identifies the structural roles, part composition and assembly relations through which these behaviors can be realized. The resulting assembly intent is represented as:

$$G = (P, E, I) \tag{2}$$

where $P$ contains identified parts with structural roles and functional descriptions; $E$ contains pairwise support, contact relations, connection and, where applicable, motion; and $I$ describes collective assembly intent, including support arrangements, tier ordering, bracing, enclosures and spatial separation. The selected concept and functional-behavior descriptions provide the basis for these structural decisions.

To support the geometric realization of the selected assembly intent, AIDA develops an assembly realization contract that progressively specifies part dimensions, spatial organization and mechanical interfaces. The available specifications are represented as

$$\mathcal{C}_{\mathrm{asm}}^{(0)} = (P_c, E_c, \Lambda, \Omega, \Gamma_{\mathrm{spec}}), \tag{3}$$

where $P_c$ and $E_c$ denote standardized part and relation records, $\Lambda$ specifies assembly-group and layout conditions, $\Omega$ defines the nominal envelope specifications, and $\Gamma_{\mathrm{spec}}$ represents explicit interface and mating specifications. To construct this initial contract, the selected assembly intent is elaborated with nominal part dimensions, connection attributes, interface and mating specifications, and assembly-level grouping and layout conditions. Deterministic adaptation then standardizes the resulting part and relation specifications and their references for subsequent spatial computation. AIDA therefore resolves the world poses of the constituent parts to establish their spatial arrangement for subsequent interface localization and geometric construction.

For each of the $N$ standardized parts, let $d_i = (d_{i,x}, d_{i,y}, d_{i,z})^{\top} \in \mathbb{R}^3$ denote its positive nominal dimensions in the local coordinate frame and $q_i = (t_i, R_i)$ denote its world pose, with $t_i \in \mathbb{R}^3$ and $R_i \in SO(3)$. A local point $x^l$ maps to the world frame as

$$x^w = t_i + R_i x^l. \tag{4}$$

The assembly pose configuration $Q = \{q_i\}_{i=1}^{N}$ is determined through relation-driven initialization, optional numerical refinement, and explicit mating resolution. These computations use nominal bounding boxes and specified interface constraints before the generation of detailed CAD geometry.

Initialization selects a structural root from directed support relations, with structural-role priority and nominal box volume used when no suitable support root is available. The root center is placed at

$$t_r = (0,0,\frac{d_{r,z}}{2})^{\mathsf{T}}, \tag{5}$$

positioning its nominal base at z=0. A breadth-first traversal propagates placements through the relation graph. The general parent–child placement rule is

$$t_c = t_p + \begin{bmatrix} s_x \\ s_y \\ 0 \end{bmatrix} + \frac{1}{2} n \odot (d_p + d_c), \tag{6}$$

where $t_p$ and $t_c$ denote the center positions of the parent and child parts in the assembly coordinate frame, respectively; $s_x, s_y$ are placement offsets determined from the parent dimensions and child count, $n$ is the relation-dependent placement direction, and $\odot$ denotes componentwise multiplication. Supported rules for support, tiers, enclosures, cross-bracing, inclination and cantilevers are then applied sequentially. Explicit assembly-plan conditions can update earlier heuristic placements, producing $Q^{\mathrm{init}}$.

When numerical refinement is enabled and compatible interfaces are present, for each assembly relation $e = (i, j)$ let $c_{e,i}, c_{e,j}$ denote local reference points, and $a_{e,i}, a_{e,j}$ denote the reference directions. The axes point in the same direction at alignment. The differences between these reference points and directions, after transformation into the assembly coordinate frame, define the nominal alignment residual

$$r_e(Q) = \begin{bmatrix} R_j a_{e,j} - R_i a_{e,i} \\ (t_j + R_j c_{e,j}) - (t_i + R_i c_{e,i}) \end{bmatrix}. \tag{7}$$

This residual measures directional mismatch and reference-point separation. All lengths enter the computation as numerical values in millimeters. After this, we can get the numerical refinement which minimizes

$$L(Q) = \sum_{e \in E_{\text{opt}}} \| r_e(Q) \|_2^2 + \lambda_{\text{env}} L_{\text{envelope}}(Q) + \lambda_{\text{ov}} L_{\text{overlap}}(Q), \tag{8}$$

where $E_{\text{opt}}$ contains the compatible relations, and $\lambda_{\text{env}}$ and $\lambda_{\text{ov}}$ control the relative contributions of the envelope and overlap penalties, respectively. The envelope term $L_{\text{envelope}}(Q)$ penalizes transformed nominal-box corners outside the numerical envelope bounds. The overlap term $L_{\text{overlap}}(Q)$ uses fixed nominal dimensions and world-center separations to approximate potential part overlaps. Both terms employ softplus-based penalties; geometric interference is subsequently evaluated on the realized solids.

Translations are initialized from $Q^{\text{init}}$, while rotations are parameterized from the identity:

$$t_i^{(0)} = t_i^{\text{init}}, \qquad R_i^{(0)} = \mathbf{I}_3, \qquad R_i = \exp([\omega_i]_\times), \tag{9}$$

where $[\omega_i]_\times$ is the skew-symmetric matrix associated with $\omega_i \in \mathbb{R}^3$. Adam[41] updates translations and rotation parameters, including those of the structural root. When numerical refinement succeeds, the optimized poses are adopted; otherwise, the initial configuration is retained.

Explicit host-target mating is resolved after numerical refinement or bypass. The mating axes are first aligned according to the specified interface orientations, followed by the resolution of translational offsets. Let $t_h^0, t_j^0$ denote the current centers of the host and target parts, $o_e$ denote their target relative center offset derived from the interface references and seating conditions, and $\delta_h, \delta_j$ denote their translation increments. The projected mating condition is

$$P_e[(t_j^0 + \delta_j) - (t_h^0 + \delta_h) - o_e] = 0, \tag{10}$$

or equivalently,

$$P_e(\delta_j - \delta_h) = P_e(o_e - t_j^0 + t_h^0). \tag{11}$$

For a unit world-frame mating axis $a_e$, the projection is

$$P_e = \begin{cases} \mathbf{I}_3 - a_e a_e^{\mathsf{T}}, & \text{coaxial mating,} \\ \mathbf{I}_3, & \text{seated mating.} \end{cases} \tag{12}$$

Coaxial mating constrains transverse displacement while leaving axial translation free[42]. Seated mating additionally constrains axial placement through the depth-dependent offset $o_e$. Equations are assembled by mating-connected component, with one node’s translation increment fixed in each component, and the remaining increments are determined by linear least squares. Updated poses are accepted when the mating checks pass; otherwise, the pre-mating configuration is retained. The adopted poses are used to reconstruct layout and interface records and subsequently place the generated solids.

Using the adopted poses, the system constructs shared world-frame interface points $p_e$ and surface normals $n_e$ from nominal part boxes and assembly relations. For participating part $k \in \{i, j\}$, the inverse rigid transformation gives

$$p_{e,k}^{l} = R_k^{\mathsf{T}}(p_e - t_k). \tag{13}$$

Opposing interface surface normals are expressed locally as

$$n_{e,i}^{l} = R_i^{\mathsf{T}} n_e, \qquad n_{e,j}^{l} = -R_j^{\mathsf{T}} n_e. \tag{14}$$

These layout-derived points and directions computed from the assembly layout describe the nominal connection geometry. Explicit interface specifications separately provide feature dimensions, opening axes and mating parameters. These two sources provide complementary geometric information for subsequent feature planning and CAD construction.

To enable the reuse of base geometry, AIDA groups part instances according to their types, structural roles, materials, nominal dimensions, and key features. The resulting mapping $\Pi$ assigns each instance $i$ to a prototype $\pi(i)$. Instances sharing a prototype reuse the same base-geometry generation task while retaining their own poses and interface requirements.

An instance-level feature plan $F$ combines explicit interface specifications, supported connection rules and geometric parameters. The explicit interface-design channel supports circular pockets, annular grooves and circular through-holes; additional operations, including dado and cross-lap cuts, are provided by supported connection templates. Plans identify host parts, feature types, local positions, axes and dimensions. Where applicable, host-feature dimensions are derived from mating-part cross-sections and nominal clearances. The plans are converted into instance-specific operations and parameters $\mathcal{O}_i$.

The accumulated realization contract is therefore

$$\mathcal{C}_{\mathrm{asm}} = (P_c, E_c, \Lambda, \Omega, Q, \Gamma, \Pi, F), \tag{15}$$

where $\Gamma$ collects explicit interface specifications and layout-derived interface references. The contract now provides the spatial, interface and instance-level information used for geometric construction.

For each prototype, a PartAgent generates CadQuery code from its structural role, target dimensions and base-geometry requirements. Executing the code produces a local B-Rep body. To match its target bounding dimensions, the body undergoes independent axis scaling and centering:

$$\sigma_\alpha = \frac{L_\alpha^{\mathrm{target}}}{L_\alpha^{\mathrm{actual}}}, \qquad \alpha \in \{x, y, z\}, \tag{16}$$

$$x' = \mathrm{diag}(\sigma_x, \sigma_y, \sigma_z)(x - c_{\mathrm{bbox}}), \tag{17}$$

where $c_{\mathrm{bbox}}$ is the original bounding-box center. Instance-specific features are constructed after this adjustment, so their specified dimensions are applied to the dimension-adjusted body.

For supported features, local tool solids are constructed from $\mathcal{O}_i$ and applied through Boolean operations. For example, a specified circular feature diameter $d$ determines a nominal cylindrical cutter radius $\frac{d}{2}$, with its position, axis and cutting depth supplied by the feature plan. Depending on the connection template, operations modify the host or both participants. The resulting local instance geometry is

$$M_i^{\text{local}} = J_i(M_{\pi(i)}^{\text{proto}}; \mathcal{O}_i), \tag{18}$$

where $M_{\pi(i)}^{\text{proto}}$ is the dimension-adjusted prototype and $J_i$ applies the instance operations. For an instance requiring no additional features, $J_i$ is the identity. Each local body is then placed using its adopted pose:

$$M_i^{\text{world}} = T(q_i)(M_i^{\text{local}}), \qquad \mathbf{T}(q_i) = \begin{bmatrix} R_i & t_i \\ \mathbf{0}_{1\times 3} & 1 \end{bmatrix}. \tag{19}$$

Here, $T(q_i)$ denotes the rigid action represented by the homogeneous matrix $\mathbf{T}(q_i)$. The positioned solids form the named multi-part assembly $M_{\text{asm}}$, retaining individual part identities.

Part-level diagnostics examine B-Rep validity and positive volume. Boundary representations describe solids through their bounding surfaces and topology[43]. Feature diagnostics assess cutter engagement and material removal. Assembly-level checks measure applicable contact conditions, distances and intersection volumes, including

$$V_{ij}^{\cap} = \text{Vol}(M_i^{\text{world}} \cap M_j^{\text{world}}). \tag{20}$$

Measurements are interpreted using the relevant assembly relations and checking criteria. Native assembly checks operate on the realized in-memory solids. A separate delivery check exports and independently re-imports named STEP files to inspect part correspondence, solid validity and volume consistency. Geometric measurements and execution reports provide evidence for the supervisory process described below.

## Centralized Supervisor–Specialist Multi-Agent Architecture

We propose an architecture which separates global design coordination from specialized task execution to ensure the coherent design progression towards an integrated assembly design solution. The architecture comprises a Global Supervisor, specialist model roles, prototype-level PartAgents, deterministic computational tools and persistent design state. Specialist functions encompass requirement interpretation, concept development, FBS-based functional and structural design, assembly and interface planning, and prototype-level CAD generation. The first four are implemented through stage-specific large language model (LLM) calls, whereas PartAgents execute individual prototype-generation tasks. Computational tools provide specification validation, spatial and mating resolution, instance machining, assembly reconstruction and geometric inspection. The Supervisor coordinates these capabilities across both design reasoning and geometric execution.

Specialist tasks are connected through persistent state. Each role receives task-relevant upstream decisions, constraints and review feedback and records its outputs for subsequent use. Design stages follow their information dependencies, while different prototype-generation tasks can run in parallel. These records enable the Supervisor to inspect and revise intermediate design decisions and resume relevant downstream workflows.

Local reviews and deterministic checks support the use of intermediate results in downstream design and computation. Knowledge-assisted concept review and intent-deviation assessment provide feedback on candidate concepts. FBS review evaluates the relationship between expected behaviors, structural roles and assembly organization and can direct bounded revisions to behavior, part or assembly descriptions. Specification and geometric checks examine references, interface parameters, layout conditions and generated solids; code-execution diagnostics and conditional vision-language model (VLM) reviews provide additional feedback. Depending on the check and its control rule, a result triggers local revision, blocks execution or is retained as a diagnostic report.

The Global Supervisor governs the overall design process through a Supervisor-Guided Iterative Review–Refinement Loop. At designated checkpoints following concept development and initial CAD generation, as well as when execution exceptions or design inconsistencies arise, the Supervisor evaluates the current design against the original requirements, accumulated design states, local review results, and geometric evidence.

Based on this assessment, it determines the next course of action, including advancing the design process, invoking or resuming specialist workflows, executing computational or diagnostic tools, and directly modifying design decisions or geometric implementations.

The Supervisor selects these actions according to the current design state and the level of intervention required. When the existing design decisions adequately support subsequent realization, the Supervisor proceeds with the relevant design or computational tasks. When functional behavior or assembly organization requires reconsideration, it can re-engage the corresponding specialists or directly revise structural decisions. Incomplete or inconsistent dimensions, connections, and interface specifications can be addressed through renewed planning or targeted specification changes. When geometric results diverge from the adopted specifications, the Supervisor can invoke computational tools, adjust spatial configurations, or modify local CAD implementations. Execution failures can also be addressed while retaining unaffected design artifacts. In this way, supervisory decisions guide both forward design progression and targeted interventions across different levels of design abstraction.

The selected actions are implemented through specialist workflows, computational tools, and supported modifications to the persistent design state. Revisions to upstream design decisions invalidate the corresponding downstream records and previous assessments according to predefined dependency rules, while changes to spatial layouts or CAD implementations are followed by the necessary reconstruction and consistency checks. The updated design states and geometric evidence are subsequently returned to the Supervisor for further assessment, enabling continued design development and targeted revision within the available execution budget.

## Implementation details

AIDA is implemented in Python, using CadQuery for parametric solid construction, OCP/OpenCASCADE for B-Rep operations and STEP processing, and PyTorch[44] for differentiable spatial refinement. The Global Supervisor invokes and resumes the design workflow and computational modules through the external execution environment.

In the reference experimental configuration, the recorded model identifier for the Global Supervisor is gpt-6.1-sol, with reasoning effort set to high. Stage-specific reasoning, prototype CAD generation and applicable visual review use gpt-5.6-luna, with reasoning effort set to low. Specialist roles are implemented through task-specific prompts and selected state contexts. Prototype generation uses a thread pool with up to five workers, while rendering is serialized using a lock.

Numerical refinement uses Adam with $\lambda_{\mathrm{env}} = 0.05$ and $\lambda_{\mathrm{ov}} = 0.3$, translation and rotation learning rates of 0.5 and 0.02, respectively, and a maximum of 3,000 steps. The softplus sharpness is 10. Deterministic initialization uses a ground-referenced vertical convention, whereas the numerical envelope term evaluates origin-centerd bounds. Explicit mating resolution follows numerical refinement, and the resulting configuration is assessed by downstream geometry checks.

## Evaluation protocols

Conceptual planning evaluation: One archived output per method and design brief was selected according to documented eligibility criteria. GPT-6.2 Astra, requested with extra-high reasoning effort, assessed each output independently with method labels withheld. Assessments required explicit evidence from the generated output rather than inference of unstated decisions.

Assembly-realization evaluation: All applicable experimental conditions used GPT-5.4 with low reasoning effort. Acceptance criteria were defined independently of the generator. Interface alignment tolerances were 0.5 mm and 1.0°, repeated-part dimensional tolerance was 0.1 mm, and specified feature dimensions were evaluated within 0.2 mm.

End-to-end CAD evaluation: B-Rep validity was assessed through independent STEP read-back and solid validation. Confirmed complete delivery additionally required the specified files, documentation and verified instance correspondence. Overlapping part pairs were flagged when their intersection volume exceeded both 0.001 $mm^3$ and 1% of the smaller solid's volume.

Human evaluation and supervisory involvement: Participants provided informed consent. Holm correction was applied covering two rating dimensions. Supervisory involvement was coded separately for design responsibility (D0–D3) and direct geometry authorship (G0–G2).

## Data availability

The datasets generated and analyzed in this study, including the design benchmarks, generated CAD assemblies and evaluation results, will be made publicly available upon publication at https://github.com/Lingjia-Zhang/AIDA-Automated-design-of-multi-part-CAD-assemblies-from-open-ended-functional-intent. Source data are provided with this paper.

## Code availability

The source code for AIDA will be made publicly available upon publication at https://github.com/Lingjia-Zhang/AIDA-Automated-design-of-multi-part-CAD-assemblies-from-open-ended-functional-intent.

## Acknowledgements

The authors would like to acknowledge the financial support from the National Natural Science Foundation of China (52575300) and the National Key R&D Program of China (2022YFB4702400).

## Author contributions

L.Z. conceived and led the research, developed the methodology and software, designed and conducted the experiments, analyzed the data and wrote the manuscript. T.H.

contributed to software development, experimental evaluation and visualization. H.Z. contributed to the literature review and exploratory research. C.L. contributed to CAD software development. Y.B. supervised the research, acquired funding and revised the manuscript.

## Competing interests

The authors declare no competing interests.